\documentclass[letterpaper, 10 pt, conference]{ieeeconf}  % Comment this line out if you need a4paper

\IEEEoverridecommandlockouts                              % This command is only needed if 
\usepackage{amsmath,amsfonts}
\usepackage{algorithmic}
\usepackage{algorithm}
\usepackage{array}
\usepackage[caption=false,font=normalsize,labelfont=sf,textfont=sf]{subfig}
\usepackage{textcomp}
\usepackage{stfloats}
\usepackage{url}
\usepackage{verbatim}
\usepackage{graphicx}
\usepackage{cite}
\usepackage{booktabs}
\usepackage{bm}
\usepackage{etoolbox}
\usepackage[hidelinks]{hyperref}
\title{\LARGE \bf
EnvDex: Learning Dexterous Manipulation with
Environmental Contacts from One Object Trajectory
and Scene Geometry
}
\author{
    Yicheng Ma$^{1,2,*}$,
    Xidan Zhang$^{1,2,*}$,
    Hongze Ke$^{1,2}$,
    Muyang Shi$^{3}$,
    Yiyang Liu$^{1,2}$,
    and Huixu Dong$^{1,2,\dagger}$%
    \thanks{$^{1}$ Grasp Lab, Zhejiang University, China.}%
    \thanks{$^{2}$ Torch Kernel Co., Ltd.}%
    \thanks{$^{3}$ Department of Engineering,
    University of Cambridge, UK.}%
    \thanks{$^{*}$ Equal contribution.}%
    \thanks{$^{\dagger}$ Corresponding author:
    {\tt\small huixudong@zju.edu.cn}.}%
    \thanks{This work has been submitted to the IEEE for possible publication. Copyright may be transferred without notice, after which this version may no longer be accessible.}%
}

\makeatletter
\apptocmd{\@maketitle}{%
    \par
    \noindent
        \begin{minipage}{\textwidth}
            \centering
            \includegraphics[width=0.92\linewidth]
                {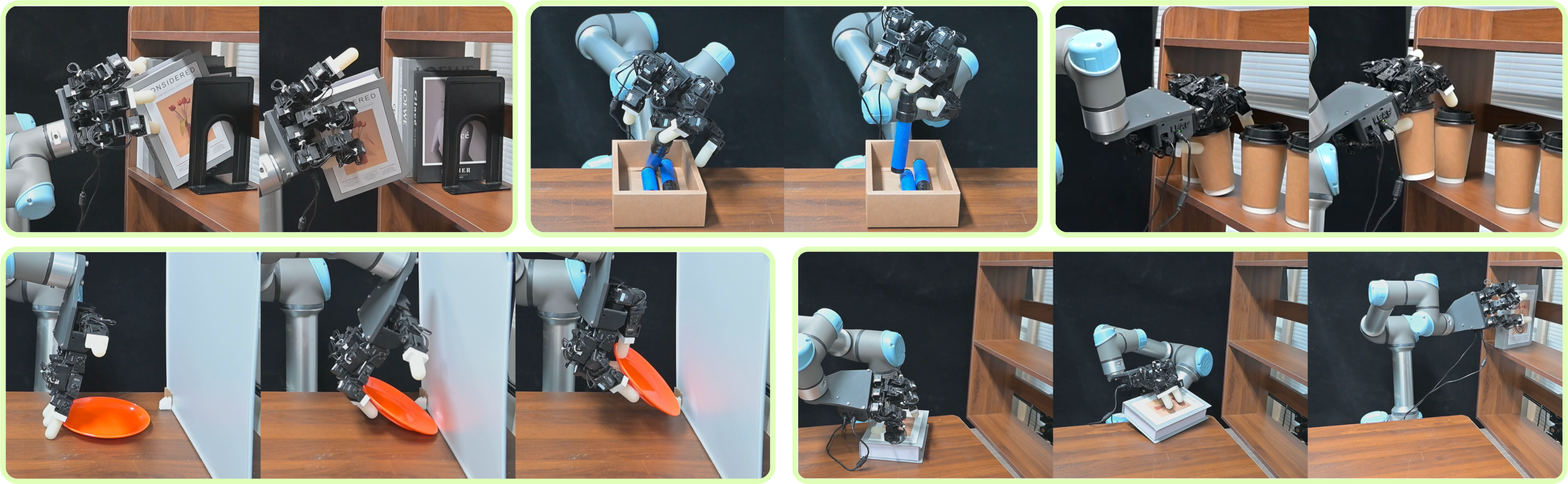}

            \def\@captype{figure}
            \caption{
                \textbf{EnvDex enables continuous dexterous
                manipulation with environmental contacts
                through sim-to-real learning.}
                Given a single object-pose trajectory and
                reconstructed scene geometry per task,
                EnvDex learns contact-rich manipulation
                policies in simulation and distills them
                into point-cloud visuomotor policies for
                real-world deployment.
                The five real-world tasks demonstrate
                uninterrupted execution involving sliding,
                pivoting, and grasping, without task-specific
                robot demonstrations.
            }
            \label{fig:teaser}
        \end{minipage}
    \par
}{}{\PackageError{teaser}{Failed to patch maketitle}{}}
\makeatother

\begin{document}

\maketitle
\setcounter{figure}{1}

\thispagestyle{empty}
\pagestyle{empty}

\begin{figure*}[t]
    \centering
    \includegraphics[width=\textwidth]{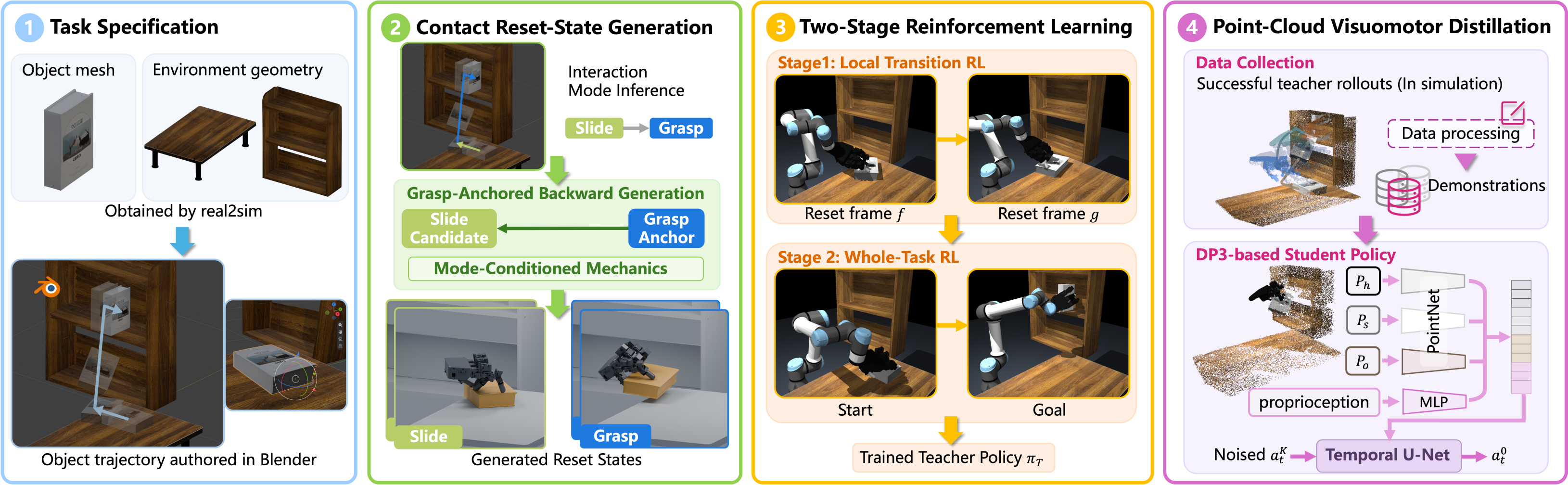}
    \caption{Overview of EnvDex. Given a single object-pose trajectory and reconstructed scene geometry, the mechanics-guided contact generator infers \textsc{Slide}, \textsc{Pivot}, and \textsc{Grasp} modes and synthesizes mechanically plausible robot reset states. A two-stage reinforcement learning framework first learns local object-motion transitions and then refines a shared policy for uninterrupted whole-task execution. Successful teacher rollouts are then distilled into a point-cloud visuomotor policy for real-robot deployment. No task-specific robot demonstrations are required.}
    \label{fig:overview}
\end{figure*}

\begin{abstract}

Objects that are difficult to grasp directly often require
sliding or pivoting against the environment before grasping.
Learning such multi-stage behaviors is challenging, as
changing contacts demand coordinated finger and wrist motions
that are difficult to demonstrate or discover through
reinforcement learning (RL) exploration.
Object-pose trajectories provide compact task guidance
but leave the required hand contacts unspecified.
We present EnvDex, which learns dexterous manipulation
with environmental contacts from a single object-pose
trajectory and reconstructed scene geometry per task,
without task-specific robot demonstrations as input.
Our contact reset-state generator synthesizes grasp
configurations and searches backward through preceding
nonprehensile frames, combining mode-conditioned mechanical
screening, inverse kinematics, and collision checks to
construct temporally compatible reset states across
\textsc{Slide}, \textsc{Pivot}, and \textsc{Grasp} modes.
Using these reset states, Local Transition RL trains a shared
goal-conditioned teacher on local object-motion transitions
with adaptive resets and successful rollout-state propagation.
Whole-Task RL then refines the policy for continuous
whole-task execution.
We distill successful teacher rollouts into point-cloud
visuomotor policies for real-world deployment.
Across five tasks, EnvDex achieves over 99\%
whole-task success with RL on two simulated robotic
platforms and 35--70\% success with distilled
visuomotor policies on real-world UR5e--LEAP. Project page: \url{https://envdex.github.io}.

\end{abstract}

%%%%%%%%%%%%%%%%%%%%%%%%%%%%%%%%%%%%%%%%%%%%%%%%%%%%%%%%%%%%%%%%%%%%%%%%%%%%%%%%
\section{Introduction}

Retrieving a book from a tightly
packed shelf or lifting a thin object from a tabletop
often requires manipulating the object before a
secure grasp is available. A dexterous hand may
first slide the object or pivot it about a support
edge to expose an accessible grasping surface.
Such behaviors exploit environmental contacts
to support and constrain object motion
\cite{dafle2014extrinsic,chen2023synthesizing,wang2025dexterous}.
However, collecting robot demonstrations is
challenging, as changing hand--object and
object--environment contacts demand coordinated
finger and wrist control~\cite{lum2025crossing}.

Reinforcement learning (RL) offers a way to
acquire such behaviors without task-specific
robot demonstrations, but discovering coordinated
contact interactions through exploration remains
challenging. Object-pose trajectories can help
structure this learning problem by specifying
the desired object motion without prescribing
robot configurations or actions.
Prior work has leveraged object motion for
robot learning.
PGDM uses object trajectories and pre-grasp
states~\cite{dasari2023learning}, while
Human2Sim2Robot recovers object motion and
hand initialization from human video
\cite{lum2025crossing}.
DexMV and DexTrack exploit richer hand--object
motion~\cite{qin2022dexmv,liu2025dextrack}.
Recent systems further explore object-conditioned
manipulation and visual policy learning
\cite{kedia2026simtoolreal,ma2026sidslidingdistributionrobust,liu2026gottobjectcentricdexterousmanipulation,chen2025vividex}.
Yet an object trajectory alone does not specify how the robot should establish and transition between contacts, making it difficult to construct feasible robot states for learning contact-rich manipulation.

Contact planning and synthesis offer tools
for resolving this ambiguity.
Contact Mode Guided Motion Planning, HiDex,
and STOCS reason about contact modes,
geometric constraints, and manipulation
trajectories~\cite{cheng2022contact,cheng2023enhancing,zhang2025simultaneous}.
Lightning Grasp introduces Contact Fields
for efficient contact search and kinematic
realization~\cite{yin2025lightning}, while
Mana synthesizes functional grasp keyframes
\cite{yin2026mana}.
For object-trajectory-guided learning,
however, useful reset states should satisfy
two complementary requirements.
First, contacts must support the intended
motion under the current environmental mode.
Second, they should be compatible with
subsequent grasp acquisition.
A locally plausible sliding or pivoting contact
may leave the hand poorly positioned for
grasping, whereas proximity to a future
grasp alone does not ensure sufficient
driving capability. Both future grasp
compatibility and local interaction mechanics
must therefore guide contact generation.

Even with suitable reset states, learning
a sequence of contact-rich interactions remains difficult.
Training from the natural task start can
delay exploration of later interactions.
Reset-based approaches address this by exposing
policies to intermediate states
\cite{florensa2017reverse,bauza2024demostartdemonstrationledautocurriculumapplied,yin2026emergent}.
However, generated resets may differ
from states actually reached by the policy. 
This is particularly relevant in nonprehensile
manipulation, where hand--object contact configurations
can evolve substantially during execution.
Moreover, success on isolated local transitions does
not guarantee uninterrupted whole-task execution.

% We present \emph{EnvDex}, which learns dexterous manipulation
% with environmental contacts from a single object-pose trajectory
% and reconstructed scene geometry per task, without task-specific
% robot demonstrations as input. 
% EnvDex generates mechanically plausible and temporally
% compatible reset states across sliding, pivoting,
% and grasping, using grasp-anchored backward generation
% and mode-conditioned mechanical screening.
% These states facilitate local transition learning
% and subsequent whole-task refinement through
% two-stage RL.
% The learned behaviors are distilled into point-cloud
% visuomotor policies for real-world deployment.
% Our contributions are:
% Our contributions are as follows:
We present \emph{EnvDex}, which learns dexterous manipulation
with environmental contacts from a single object-pose
trajectory and reconstructed scene geometry per task,
without task-specific robot demonstrations.
EnvDex combines mechanics-guided reset-state generation,
two-stage RL, and point-cloud visuomotor distillation
for continuous real-world manipulation.
Our contributions are:
\begin{itemize}
    \item A contact reset-state generator combining
    grasp-anchored backward generation with mode-conditioned mechanical screening to construct diverse, temporally compatible, mechanically plausible robot initializations.

    \item A two-stage RL framework combining
    success-adaptive reset sampling, propagation of
    successful terminal states, and whole-task refinement for uninterrupted manipulation.

    \item A real-to-sim-to-real pipeline integrating
    scene reconstruction, simulation-based policy learning,
    and point-cloud visuomotor distillation, validated
    across five dexterous manipulation tasks involving
    environmental contacts.
\end{itemize}

\section{Methodology}
\label{sec:method}

\subsection{Problem Formulation and Overview}
Given reconstructed object and environment geometry
$\mathcal O$ and $\mathcal E$, a robot model, and a single
object-pose reference per task,
\begin{equation}
\mathcal T_O=\{(t_k,T_{WO}^{k})\}_{k=0}^{K-1},
\label{eq:object_trajectory}
\end{equation}
where $t_k$ is the timestamp, $T_{WO}^{k}\in\mathrm{SE}(3)$
is the world-frame object pose at index $k$, and $K$ is
the number of reference poses, we aim to learn dexterous
manipulation without task-specific robot demonstrations.
The reference is authored in Blender without robot poses,
hand-contact annotations, or actions.
As shown in Fig.~\ref{fig:overview}, EnvDex generates
mechanically plausible reset states along the reference,
trains a goal-conditioned teacher through two-stage RL,
and distills it into a point-cloud visuomotor policy.

%%%%%%%%%%%%%%%%%%%%%%%%%%%%%%%%%%%%%%%%%%%%%%%%%%%%

\subsection{Contact Reset-State Generation}
\label{sec:generator}

\subsubsection{Interaction Modes}

We infer object--environment interactions from
reference motion and reconstructed support
geometry. Let $\mathbf p_o$, $\mathbf v_o$,
and $\boldsymbol\omega_o$ denote the object
reference point, its linear velocity, and
the object angular velocity, respectively.
For an object point $\mathbf p_c$ near an
environmental support, its reference velocity is
$\mathbf v_c=\mathbf v_o+
\boldsymbol\omega_o\times(\mathbf p_c-\mathbf p_o)$,
with all quantities expressed in the world frame.
Persistent planar support is assigned to
\textsc{Slide}, including stationary intervals,
while approximately stationary edge contacts
during rotation indicate \textsc{Pivot}.
Support-free motion is assigned to \textsc{Grasp},
with support acquisition and release marking
mode transitions.
We reject environmental interpenetration and
regularize mode assignments temporally.

% \textbf{Grasp-anchored backward generation.}
\subsubsection{Grasp-anchored backward generation}
We first generate temporally compatible configurations
along each \textsc{Grasp} segment.
We sample scene-accessible object-relative wrist
poses and use Contact Fields~\cite{yin2025lightning}
to construct reachable object-surface contact domains.
Let $\mathcal C_H$ denote the hand--object
contact set, $\mathbf f_H$ the stacked contact
forces, and $G_H=G_H(\mathcal C_H)$ the grasp
map mapping these forces to an object wrench.
With gravitational wrench $\mathbf w_g$,
we seek gravity-compensating forces
$\mathbf f_H^{\rm hold}$ and internal
preload forces $\mathbf f_H^{\rm pre}$:
\begin{equation}
\begin{gathered}
\mathbf f_H=\mathbf f_H^{\rm hold}
+\mathbf f_H^{\rm pre},\\
G_H\mathbf f_H^{\rm hold}+\mathbf w_g\simeq0,
\quad G_H\mathbf f_H^{\rm pre}\simeq0.
\end{gathered}
\label{eq:grasp_wrench}
\end{equation}
We fix one active normal component of the preload
to a positive reference value. The holding and
preload forces each satisfy unilateral Coulomb
friction cones.
Following Lightning Grasp~\cite{yin2025lightning},
optimized object contacts are mapped to hand-surface
contacts through Contact Fields and realized by hand IK.

We use multiple configurations at the first
\textsc{Grasp} frame as anchors for backward
contact search. At each preceding \textsc{Slide}
or \textsc{Pivot} frame, we propagate
object-relative wrist poses, locally resample
wrist poses and finger contacts, and apply
mode-conditioned mechanical screening when
applicable. Only retained candidates are
propagated to earlier frames.
We retain only anchors that admit mechanically
screened, temporally compatible state chains
spanning the grasp segment and reaching the
start of the preceding nonprehensile sequence;
subsequent collision checks further prune candidates.

% \textbf{Mode-conditioned mechanics.}
\subsubsection{Mode-conditioned mechanics}

\textbf{Slide.}
Let $(\mathbf F_m,\boldsymbol\tau_m)$ denote
the resultant force and torque from
$G_H(\mathcal C_H)\mathbf f_H+\mathbf w_E+\mathbf w_g$,
where $\mathbf w_E$ is the environmental wrench.
All wrenches are expressed about the object
center of mass.
Let $(\mathbf u,\mathbf v,\mathbf n)$ be an
orthonormal support frame with normal $\mathbf n$.
For a nonzero reference planar twist with
tangential velocities $v_u,v_v$ and angular
velocity $\omega_n$ about $\mathbf n$, we define
\begin{equation}
\begin{aligned}
\mathbf r_p &=
\frac{1}{F_0}
[\mathbf u^\top\mathbf F_m,\,
 \mathbf v^\top\mathbf F_m,\,
 \mathbf n^\top\boldsymbol\tau_m/\ell]^\top,\\
\mathbf d_p &=
\frac{\mathbf v_p}{\|\mathbf v_p\|_2},
\quad
\mathbf v_p=[v_u,v_v,\ell\omega_n]^\top.
\end{aligned}
\label{eq:slide_drive}
\end{equation}
Here $F_0=m_O^{\rm nom}g$ is the nominal
object weight, $\ell$ is a characteristic
length scale, $\mathbf r_p$ is the normalized
planar wrench, and $\mathbf d_p$ is the
normalized reference-motion direction.
We favor positive drive along $\mathbf d_p$
while penalizing transverse residuals
$(I-\mathbf d_p\mathbf d_p^\top)\mathbf r_p$,
normal forces, and tilting torques.

We use an ellipsoidal limit-surface
approximation with isotropic in-plane
friction~\cite{zhou2019pushing}:
\begin{equation}
\begin{aligned}
\mathbf z&=[v_u,v_v,r_f\omega_n]^\top,\\
\begin{bmatrix}
F_{E,u}\\F_{E,v}\\\tau_{\rm spin}/r_f
\end{bmatrix}
&=-\mu_{\rm eff}N_E
\frac{\mathbf z}{\|\mathbf z\|_2}.
\end{aligned}
\label{eq:slide_limit_surface}
\end{equation}
Here $F_{E,u}$ and $F_{E,v}$ are tangential
friction-force components, $\tau_{\rm spin}$
is the frictional torque about $\mathbf n$,
$\mu_{\rm eff}$ is the effective friction
coefficient, and $r_f$ is the support-friction
radius.
With resultant hand force $\mathbf F_H$
and gravitational force $\mathbf F_g$,
the normal load
$N_E\simeq-\mathbf n^\top
(\mathbf F_H+\mathbf F_g)\geq0$
couples hand pressure with frictional resistance.
We constrain the center of pressure to the
support patch and optimize contact forces
to favor positive drive while penalizing
effort and wrench residuals.
The resulting solutions are used to
filter contact candidates.

% \subsubsection{Pivot}
\textbf{Pivot.}
Let $\mathbf p_0$ lie on the fitted support axis
and let $\mathbf a$ be its unit direction,
oriented with the reference rotation.
We screen for hand-contact forces satisfying
\begin{equation}
\begin{gathered}
\mathbf f_H\in\mathcal K_H,\qquad
\sum_i f_{n,i}\leq B_H,\\
\mathbf a^\top\boldsymbol\tau_{H,p_0}>0,\\
\mathbf a^\top(
\boldsymbol\tau_{H,p_0}
+\boldsymbol\tau_{g,p_0})
\geq\delta_\tau,
\end{gathered}
\label{eq:pivot_drive}
\end{equation}
where $\mathcal K_H$ denotes the unilateral
Coulomb friction cones, $f_{n,i}$ is the normal
force magnitude at contact $i$, and $B_H$
is an assumed shared normal-load budget.
The torques $\boldsymbol\tau_{H,p_0}$ and
$\boldsymbol\tau_{g,p_0}$ arise from hand
contacts and gravity about $\mathbf p_0$,
respectively, and $\delta_\tau$ is the
minimum axial driving-torque margin.
These conditions test bounded axial driving
capability rather than full support-contact
feasibility.

\begin{figure}[t]
    \centering
    \includegraphics[width=0.97\columnwidth]{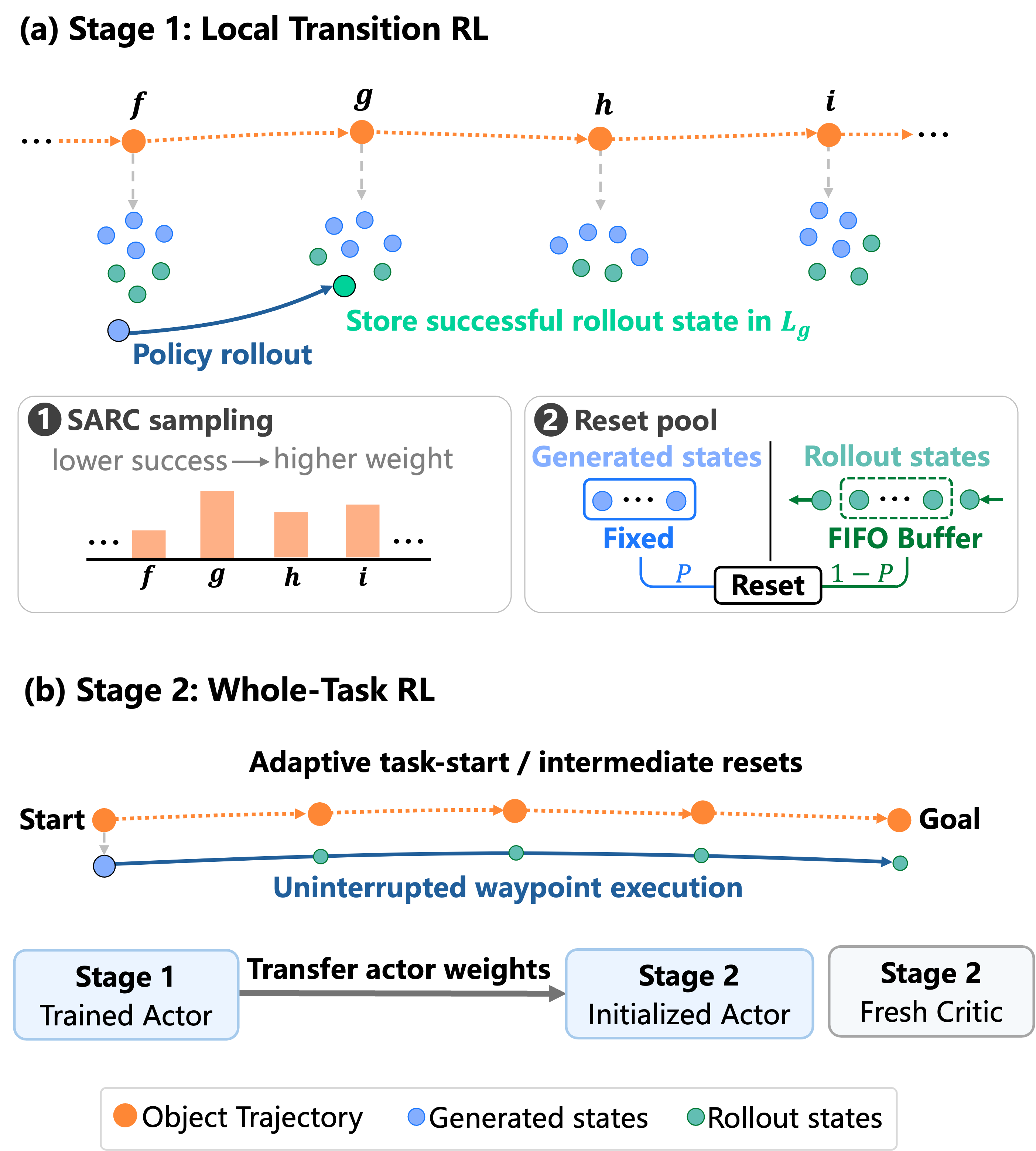}
    \caption{
        Two-stage reinforcement learning framework.
        (a) Local Transition RL uses success-adaptive
        source-frame sampling and propagates successful
        terminal states to downstream reset pools.
        (b) Whole-Task RL inherits the Stage-1 actor,
        initializes a fresh critic, and learns
        uninterrupted waypoint execution with
        adaptive task-start and intermediate resets.
    }
    \label{fig:rl_pipeline}
\end{figure}

% \textbf{Reset-state construction.}
\subsubsection{Reset-state construction}
For upstream \textsc{Slide} and \textsc{Pivot}
candidates, optimized contacts are realized
through Contact Fields and hand IK.
After mechanical and collision checks, we
retain multiple candidates per frame, favoring
compatible wrist poses and finger contact
regions across neighboring frames.
For arm-mounted hands, whole-arm IK determines reachable
arm configurations, followed by scene collision checks.
The resulting reset bank is
\begin{equation}
\mathcal G_k=\{s_k^j\}_{j=1}^{N_k},
\qquad
s_k^j=(T_{WO}^k,q_A^{k,j},q_H^{k,j}).
\label{eq:generator_bank}
\end{equation}
Here $N_k$ is the number of retained reset states
at frame $k$, and $q_A^{k,j}$ and $q_H^{k,j}$
denote the arm and hand joint configurations
of the $j$-th state, respectively.
For the standalone Shadow Hand, the wrist pose replaces
the arm joint configuration.
At reset, positions are restored, velocities zeroed,
and joint targets synchronized. These states are RL
initializations, not executable hand trajectories.

\subsection{Two-Stage Reinforcement Learning}
\label{sec:two_stage_rl}

Using the generated reset banks, we train a
goal-conditioned teacher shared across reference
transitions within each task
(Fig.~\ref{fig:rl_pipeline}).
The actor and critic share privileged observations
comprising hand proprioception, Cartesian wrist
state, fingertip kinematics, object and goal
features, and simulator contact and progress
signals, excluding arm joint states.
The action is
$a_t=[q_{H,t}^{\rm tar},u_{W,t}]$,
where $q_{H,t}^{\rm tar}\in\mathbb R^{d_H}$
denotes hand-joint targets and
$u_{W,t}\in\mathbb R^6$ denotes wrist-motion
commands.
On UR5e--LEAP, $d_H=16$, yielding
a $22$-D action. The wrist twist commands
$u_{W,t}=[{}^H v_{H,t}^{\rm cmd},
{}^H\omega_{H,t}^{\rm cmd}]$ comprise linear
and angular velocities expressed in the
hand frame $H$ and are mapped to arm
targets through IK.
On the standalone Shadow Hand, $d_H=18$,
yielding a $24$-D action with platform-specific
wrist control.
Both stages employ domain randomization
(see Implementation Details).

We measure object-pose discrepancy using
fixed object-frame keypoints $\kappa_l$:
\begin{equation}
D(T_1,T_2)=
\max_l\|T_1\kappa_l-T_2\kappa_l\|_2.
\label{eq:keypoint_error}
\end{equation}
Both stages use the same object-centric reward:
\begin{equation}
\begin{aligned}
r_t={}&w_p(e^{-e_{p,t}/\sigma_p}-1)
+w_R(e^{-e_{R,t}/\sigma_R}-1)\\
&+w_D\operatorname{clip}_{c_D}(\Delta D_t)
+w_Q\operatorname{clip}_{c_Q}(\Delta Q_t)\\
&+b_w n_t
+b_s\mathbb{1}_{\mathrm{success},t}-C_t,
\end{aligned}
\label{eq:rl_reward}
\end{equation}
where $e_{p,t}$ and $e_{R,t}$ denote
the object-center position and geodesic
rotation errors relative to the active goal
$T_t^\star$ after action $t$.
The signed keypoint progress is
$\Delta D_t=D(T_t,T_t^\star)
-D(T_{t+1},T_t^\star)$,
where $T_t$ and $T_{t+1}$ are the object poses
before and after the action.
The fingertip proximity progress is
$\Delta Q_t=Q_{t+1}-Q_t$,
where $Q$ averages the mean and second-largest
values of $\exp(-d_i/\sigma_Q)$, with $d_i$
denoting the fingertip--object surface distance.
The operator $\operatorname{clip}_c$
bounds its input to $[-c,c]$.
The $w$ terms are reward weights, the
$\sigma$ terms are tracking and proximity
scales, and $b_w,b_s$ are waypoint and
terminal success bonuses.
Here $n_t$ counts newly reached targets,
$\mathbb{1}_{\mathrm{success},t}$ indicates
terminal success, and $C_t$ penalizes wrist
effort, command changes, joint speeds,
undesirable contacts, time, and failure.
Object-motion progress is rewarded across
all interaction modes without requiring
imitation of generated hand configurations.
Both stages terminate upon success, failure,
or timeout.

\subsubsection{Stage 1: Local Transition RL}

Each episode samples a source frame $f$,
an initial state from its reset pool,
and a subsequent target frame $g$.
The target $g$ is selected within a preferred
range of accumulated reference-path distance
$\sum_{k=f}^{g-1}
D(T_{WO}^k,T_{WO}^{k+1})$,
yielding local but nontrivial transitions.
A transition succeeds when the object reaches
the target within a prescribed keypoint-distance
tolerance $\epsilon_1$.

Generated reset states alone may differ
from configurations actually reached by
the learned policy.
To reduce this mismatch, we maintain a FIFO
buffer $\mathcal L_f$ of successful terminal
states for each frame.
Upon a successful $f\!\to\!g$ transition,
the actual terminal state, including its
reached object pose and arm--hand joint
configurations, is added to $\mathcal L_g$.
The source pool
$\mathcal Q_f=\mathcal G_f\cup\mathcal L_f$
combines the generated states from
Eq.~\eqref{eq:generator_bank} with online
rollout states.
When $\mathcal L_f$ is nonempty, we sample
from $\mathcal G_f$ with probability $P$
and from $\mathcal L_f$ with probability
$1-P$.
Reset velocities are zeroed, so propagation
reuses achieved configurations rather than
assuming dynamically continuous handoffs.

To prioritize difficult transitions, our
Success-Adaptive Reset Curriculum (SARC)
maintains an exponential moving average
(EMA) success estimate $\sigma_f$ for each
source frame.
For a batch of $n_f>0$ completed attempts
from frame $f$, with observed success rate
$\hat{\sigma}_f$, the estimate is updated as
\begin{equation}
\begin{aligned}
\alpha_f &= 1-(1-\alpha)^{n_f},\\
\sigma_f &\leftarrow
(1-\alpha_f)\sigma_f
+\alpha_f\hat{\sigma}_f,
\end{aligned}
\label{eq:success_ema}
\end{equation}
where $\alpha$ is the per-attempt smoothing
coefficient.
Frames with no completed attempts retain
their previous estimates.

SARC samples source frames according to
their EMA success estimates:
\begin{equation}
\begin{aligned}
w_f &= \varepsilon+(1-\sigma_f)^\beta,\\
p(f) &= (1-\rho)
\frac{w_f}{\sum_{h\in\mathcal F}w_h}
+\frac{\rho}{|\mathcal F|}.
\end{aligned}
\label{eq:adaptive_reset}
\end{equation}
Here $\mathcal F$ denotes valid source frames,
$\beta$ controls difficulty emphasis,
$\varepsilon$ provides a minimum sampling
weight, and $\rho$ maintains uniform
exploration.
Frames with lower estimated success receive
higher sampling probability.

\subsubsection{Stage 2: Whole-Task RL}

Stage 2 begins when the minimum per-frame
EMA transition success rate
$\min_{f\in\mathcal F}\sigma_f$
remains at or above $90\%$ for $20$
consecutive PPO iterations.
We transfer the Stage-1 actor and initialize
a fresh critic, followed by critic warm-up
inspired by ADEPT~\cite{lee2026adept} and a gradual
actor learning-rate ramp-up to stabilize optimization.

Unlike Stage 1, the active goal advances
through ordered reference waypoints whenever
the keypoint distance satisfies a tolerance
$\epsilon_2$, without resetting the ongoing
episode.
Progress is computed against the same goal
before and after each action, with the error
baseline reset upon goal advancement.
Reaching the final waypoint completes the task.

Training mixes task-start and intermediate
initializations.
The intermediate-reset probability is adjusted
within prescribed bounds according to an EMA
of task-start success, decreasing when success
exceeds an upper threshold and increasing
when it falls below a lower threshold.
Whole-task evaluation always begins at
the task start.

\subsection{Point-Cloud Visuomotor Distillation}
\label{sec:visuomotor_distillation}

We distill a frozen RL teacher into a point-cloud-conditioned
diffusion policy based on DP3~\cite{Ze2024DP3}.
Successful demonstrations combine collision-checked
approach and contact acquisition, teacher-controlled
manipulation, and a terminal hold.

The visual observation comprises robot-hand ($P_h$),
target-object ($P_o$), and scene ($P_s$) point clouds, separating the target from nearby obstacles under a limited point budget. At deployment, $P_o$ and $P_s$ come from fused multi-view depth, while $P_h$ is obtained by forward kinematics of URDF-derived surface points. Robot-arm points are excluded. The 25-D proprioception comprises measured hand joints and wrist pose, excluding arm joint states. All point clouds and tool poses are expressed in the target object's initial body
frame $B_0$ to reduce sensitivity to global placement.

The policy uses independent point-cloud encoders and
proprioceptive conditioning to predict sequences of absolute
wrist poses and hand-joint targets from two consecutive
observations. For deployment, wrist poses are transformed
into robot base frame $R$:
\begin{equation}
{}^{R}\mathbf{T}_{E}^{\mathrm{cmd}}
=
{}^{R}\mathbf{T}_{B_0}\,
{}^{B_0}\mathbf{T}_{E}^{\mathrm{pred}},
\end{equation}
where $E$ denotes the tool frame (\texttt{tool0}). Independent
arm and hand controllers execute the commands.

\section{Experiments}
\label{sec:experiments}

We investigate four research questions:
\textbf{Q1}: learning multi-stage manipulation from a single
object-pose trajectory and scene geometry per task without
robot demonstrations, and comparison with pregrasp synthesis;
\textbf{Q2}: sim-to-real transfer compared with trajectory replay
and human teleoperation;
\textbf{Q3}: the roles of mode-conditioned mechanics and
grasp-anchored backward generation in contact initialization
and inter-stage handoffs; and
\textbf{Q4}: the effects of curriculum learning on learning
efficiency and whole-task performance.

\subsection{Experimental Setup}
\label{sec:exp_setup}

\subsubsection{Platforms and Tasks}
We evaluate in MuJoCo with a UR5e arm and 16-DoF LEAP hand,
and a standalone Shadow Dexterous Hand, using an NVIDIA
RTX 3090 GPU for training. Real-world experiments use
UR5e--LEAP and two RealSense L515 depth cameras.
The five tasks (Fig.~\ref{fig:teaser}) are:
\textbf{\textit{Book Placement}}, sliding a book to a table
edge before grasping and placing it on a shelf;
\textbf{\textit{Book Retrieval}}, pivoting a tightly packed
book outward for grasping and extraction;
\textbf{\textit{Marker Retrieval}}, hooking and pivoting a
marker out of a box before grasping and lifting;
\textbf{\textit{Plate Pickup}}, sliding a plate toward a
wall and pivoting it for grasping; and
\textbf{\textit{Cup Retrieval}}, pivoting a cup among
neighboring cups for grasping and extraction.

\subsubsection{Scene Geometry and Reference Authoring}
We reconstruct object and environment geometry using methods such as SAM3D\cite{sam3dteam2026sam3d3dfyimages} and point-cloud registration, and author one object-pose reference per task in the reconstructed scene using a custom Blender script, without robot poses, hand-contact annotations, or action demonstrations.

\subsubsection{Baselines and Evaluation}

In Shadow Hand simulation, we adapt the nonprehensile
pregrasp synthesis method of Chen et al.~
\cite{chen2023synthesizing} (\emph{Pregrasp}).
It synthesizes motions at manually annotated grasp-critical
keyframes and connects intermediate segments by
$\mathrm{SE}(3)$ interpolation with fixed hand--object
relative configurations within each segment, executing
the trajectories without policy learning.

On hardware, \emph{Human Teleoperation} uses a Meta Quest 3S
to control the UR5e wrist from tracked human wrist poses
and the LEAP hand by retargeting human hand keypoints
\cite{xin2025analyzingkeyobjectiveshumantorobot}.
\emph{Ours (Open-loop)} replays successful simulation
trajectories without visual feedback, whereas \emph{Ours}
deploys the learned point-cloud visuomotor policy.

We report whole-task success rates under matched task
initializations and success criteria. Simulation RL results
are mean $\pm$ standard deviation over three independent
training seeds per task (500 episodes per seed).
Pregrasp and a single distilled visuomotor policy per task
are evaluated over 100 and 500 episodes, respectively.
Real-world results use 20 trials per method and task.

\begin{figure}[t]
    \centering
    \includegraphics[width=0.95\columnwidth]{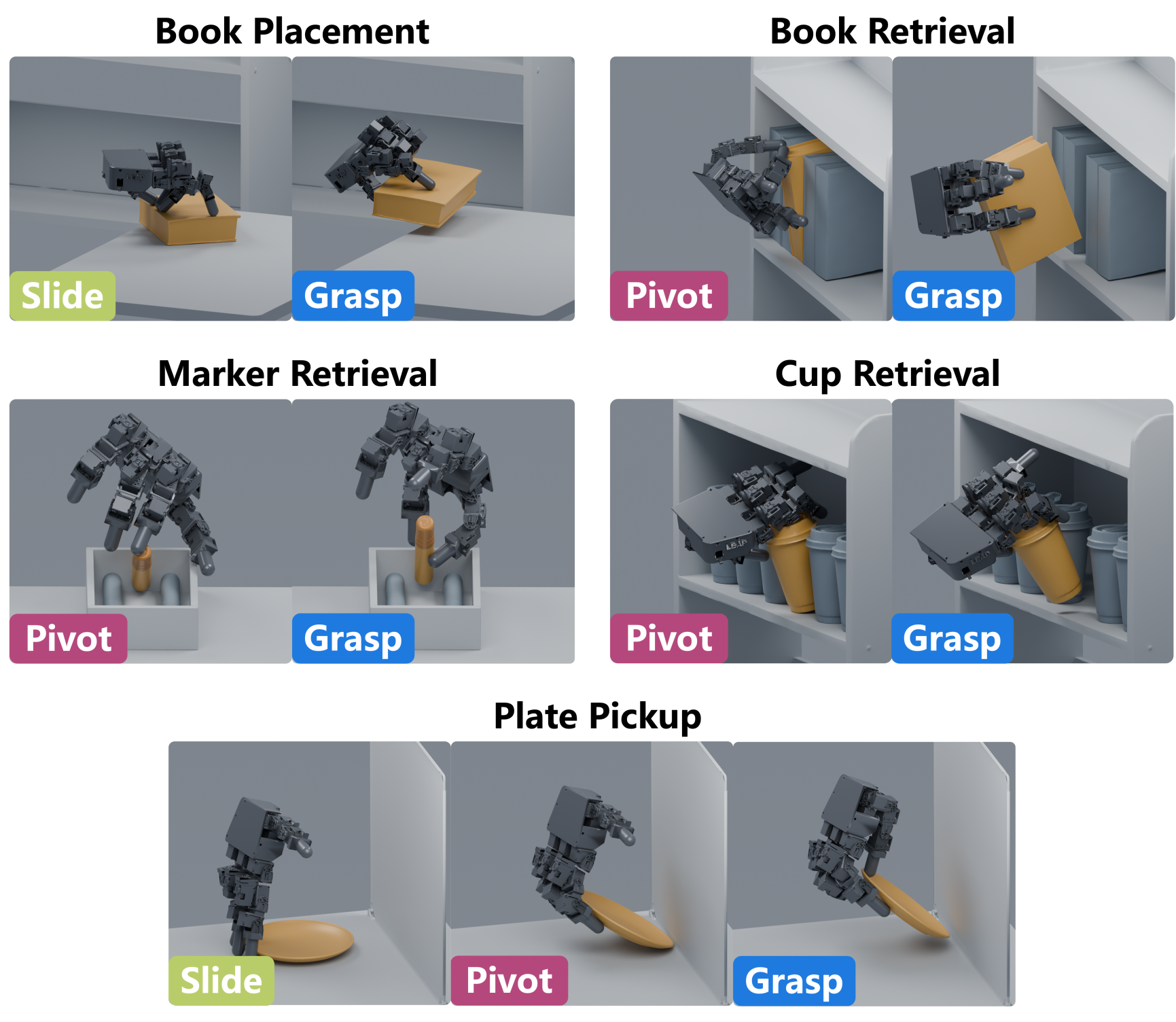}
   
    \caption{
        Representative EnvDex-generated reset states across
        five tasks on simulated UR5e--LEAP, illustrating
        \textsc{Slide}, \textsc{Pivot}, and \textsc{Grasp}
        interactions.
    }

    \label{fig:exp_gen_examples}
\end{figure}

\begin{table}[t]
    \centering
    \caption{Whole-task success rates (\%) in
    Shadow Hand simulation.}
    \label{tab:exp_shadow_comparison}
    \setlength{\tabcolsep}{1pt}
    \renewcommand{\arraystretch}{1.15}
    \begin{tabular*}{\columnwidth}{
        @{}l@{\extracolsep{\fill}}ccccc@{}
    }
        \toprule
        Method
        & \shortstack{\footnotesize Book\\
                      \footnotesize Placement}
        & \shortstack{\footnotesize Book\\
                      \footnotesize Retrieval}
        & \shortstack{\footnotesize Marker\\
                      \footnotesize Retrieval}
        & \shortstack{\footnotesize Plate\\
                      \footnotesize Pickup}
        & \shortstack{\footnotesize Cup\\
                      \footnotesize Retrieval} \\
        \midrule
        Pregrasp
        & $31.0$ & $74.0$ & $79.0$
        & $84.0$ & $21.0$ \\
        EnvDex

        & $\mathbf{99.6}{\pm}0.2$
        & $\mathbf{99.9}{\pm}0.1$
        & $\mathbf{100.0}{\pm}0.0$
        & $\mathbf{99.8}{\pm}0.2$
        & $\mathbf{99.9}{\pm}0.1$ \\
        
        \bottomrule
    \end{tabular*}
\end{table}

\begin{table}[t]
    \centering
    \caption{Whole-task success rates (\%) of RL and visuomotor
policies in UR5e--LEAP simulation.}
    \label{tab:exp_sim_distillation}
    \setlength{\tabcolsep}{1pt}
    \renewcommand{\arraystretch}{1.15}
    \begin{tabular*}{\columnwidth}{
        @{}l@{\extracolsep{\fill}}ccccc@{}
    }
        \toprule
        Policy
        & \shortstack{\footnotesize Book\\
                      \footnotesize Placement}
        & \shortstack{\footnotesize Book\\
                      \footnotesize Retrieval}
        & \shortstack{\footnotesize Marker\\
                      \footnotesize Retrieval}
        & \shortstack{\footnotesize Plate\\
                      \footnotesize Pickup}
        & \shortstack{\footnotesize Cup\\
                      \footnotesize Retrieval}\\
        \midrule
        RL
        & $99.6{\pm}0.4$
        & $100.0{\pm}0.0$
        & $99.8{\pm}0.2$
        & $99.8{\pm}0.2$
        & $99.6{\pm}0.2$ \\
        
        Visuomotor
        % evalute total 50 times:
        & $87.4$ & $97.2$ & $91.4$
        & $93.2$ & $97.6$  \\
        \bottomrule
    \end{tabular*}
\end{table}

\begin{table}[t]
    \centering
    \caption{Real-world whole-task success
    rates (\%) on the UR5e--LEAP platform.
    Human Teleop. denotes human teleoperation.}
    \label{tab:exp_real_comparison}
    \setlength{\tabcolsep}{1pt}
    \renewcommand{\arraystretch}{1.15}
    \begin{tabular*}{\columnwidth}{
        @{}l@{\extracolsep{\fill}}ccccc@{}
    }
        \toprule
        Method
        & \shortstack{\footnotesize Book\\
                      \footnotesize Placement}
        & \shortstack{\footnotesize Book\\
                      \footnotesize Retrieval}
        & \shortstack{\footnotesize Marker\\
                      \footnotesize Retrieval}
        & \shortstack{\footnotesize Plate\\
                      \footnotesize Pickup}
        & \shortstack{\footnotesize Cup\\
                      \footnotesize Retrieval} \\
        \midrule
        % 20次测试
        Human Teleop.
        & $0$ & $10$ & $5$
        & $10$ & $20$\\
        Ours (Open-loop)
        & $50$ & $60$ & $20$
        & $40$ & $60$\\
        Ours
        & $\mathbf{60}$ & $\mathbf{70}$ & $\mathbf{35}$
        & $\mathbf{50}$ & $\mathbf{65}$\\
        \bottomrule
    \end{tabular*}
\end{table}

\subsubsection{Implementation Details}

For contact generation, we sample up to
4,096 object-relative wrist poses per
search batch and retain up to eight
reset states per frame.
The nominal hand--object and effective
object--environment friction coefficients
are set to 0.45 and 0.28, respectively.
For grasp synthesis, we fix one normal
preload component to unity in normalized
force units.
Pivot screening uses a shared normal-load
budget $B_H=20F_0$ and a driving-torque
margin $\delta_\tau=0$.

We train privileged policies using PPO
with 4,096 parallel environments.
The preferred accumulated reference-path
distance between source and target frames
is 3--7\,cm.
The keypoint-distance tolerances are
$\epsilon_1=1$\,cm and $\epsilon_2=4$\,cm,
with maximum episode horizons of 160 and
600 policy steps, respectively.
During Stage 1, generated and online rollout
states are sampled with probabilities of
0.7 and 0.3 when both are available.
Each source frame maintains a FIFO buffer
of up to 128 online rollout states.
SARC uses
$(\alpha,\beta,\varepsilon,\rho)
=(0.10,1,0.05,0.20)$.
For controlled ablations, we fix the Stage-1
training budget of all two-stage variants
at 60 million environment steps before
transferring to Stage 2.
In Stage 2, the intermediate-reset probability
is initialized to 0.5 and adjusted by 0.02
within $[0,0.5]$, decreasing when the
task-start success EMA is at least 0.4
and increasing when it is at most 0.2.
The EMA uses a smoothing coefficient of
0.1 and is updated after at least 64
new task-start episodes.
We use 20 PPO iterations for critic warm-up,
followed by a 20-iteration actor learning-rate
ramp-up.
Across the five tasks, each training run
requires approximately 70--160 million
environment steps on UR5e--LEAP and
80--230 million on the Shadow Hand,
including both RL stages.

Representative reward weights are
$w_p=1$, $w_R=0.5$, $w_D=200$, $w_Q=1$,
$b_w=10$, and $b_s=300$.
The tracking and proximity scales are
$\sigma_p=0.045$\,m, $\sigma_R=0.30$\,rad,
and $\sigma_Q=0.045$\,m.
The clipping thresholds are
$c_D=0.10$\,m and $c_Q=0.20$,
with a failure penalty of 50.

For domain randomization, we typically
sample multiplicative scales uniformly from
$[0.9,1.1]$ for object mass and
$[0.8,1.2]$ for object and environment
friction coefficients.
Initial hand joint positions are uniformly
perturbed within $\pm 0.01$ rad.
Zero-mean Gaussian noise with standard
deviations of $0.02$ and $0.01$ is added
to actions and actor observations,
respectively.

For each task, we collect 80 successful
teacher demonstrations, including 30 with
varied initial hand poses, and split them
by trajectory family into 72 training and
eight validation episodes.
Each demonstration includes a 0.5-s terminal
hold.
Following 2-mm voxelization and farthest-point
sampling, the object, scene, and hand branches
contain 256, 512, and 256 points, respectively.
The policy is trained with masked clean-action
denoising and depth, calibration, and
point-cloud augmentations.

For deployment,
FoundationPose++~\cite{yan2025foundationposepp}
estimates the initial object pose defining
$B_0$, and XMem++~\cite{bekuzarov2023xmem}
propagates masks for extracting $P_o$ and
$P_s$; $P_h$ is constructed via forward
kinematics.
The policy predicts 16-step action sequences
using ten DDIM steps and executes four
commands at a nominal 20\,Hz before replanning.

\subsection{Main Results}
\label{sec:exp_main}

\subsubsection{Simulation Experiments (Q1)}
\label{sec:exp_sim}

\textbf{Generated Contact States.}
Fig.~\ref{fig:exp_gen_examples} illustrates grasp-guided
reset configurations across successive \textsc{Slide},
\textsc{Pivot}, and \textsc{Grasp} interactions.

\begin{figure}[t]
    \centering
    \includegraphics[width=\columnwidth]{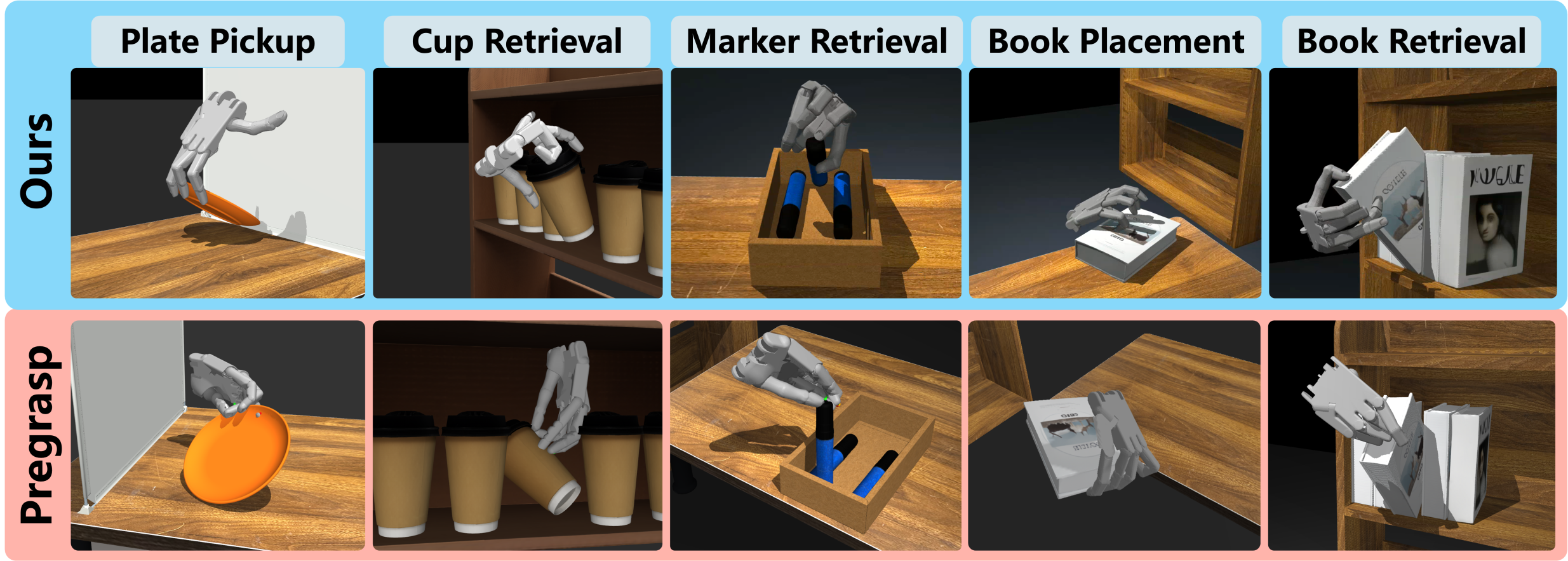}
    \caption{
        Qualitative simulation comparison between
        EnvDex and the adapted Pregrasp baseline
        across five manipulation tasks using the
        Shadow Dexterous Hand.
        Representative snapshots show the
        hand--object configurations reached by
        EnvDex (blue) and Pregrasp (pink).
    }
    
    \label{fig:exp_sim_comparison}
\end{figure}

\textbf{Shadow Hand Evaluation.}
Across all five tasks, EnvDex achieves over 99\% whole-task
success on Shadow Hand versus 21--84\% for Pregrasp
(Table~\ref{tab:exp_shadow_comparison}), demonstrating its
system-level advantage over the adapted synthesis baseline. Fig.~\ref{fig:exp_sim_comparison} illustrates the qualitative comparison.

\textbf{UR5e--LEAP Evaluation.}
Table~\ref{tab:exp_sim_distillation} shows that the RL
teachers achieve 99.6--100\% success, while the distilled
visuomotor policies achieve 87.4--97.6\%, demonstrating
that the learned manipulation behaviors are largely
preserved after distillation.

\subsubsection{Real-World Experiments}
\label{sec:exp_real}

\textbf{Real-World Performance (Q2).}
Table~\ref{tab:exp_real_comparison} compares the three methods
on UR5e--LEAP.

\emph{Human teleoperation} achieves 0--20\% success.
During nonprehensile-to-grasp transitions, the operator
often struggled to continuously reconfigure the fingers
while maintaining the object in a graspable configuration.
Deviations in object pose or hand configuration could
prevent subsequent grasp acquisition.

\emph{Ours (Open-loop)} achieves 20--60\% success,
outperforming human teleoperation and showing transfer
of simulation-learned behaviors without visual feedback.
\emph{Ours} improves success by 5--15 percentage points
over open-loop replay across all tasks, indicating
the benefit of closed-loop visuomotor execution.

\begin{figure*}[t]
    \centering
    \includegraphics[width=0.97\textwidth]{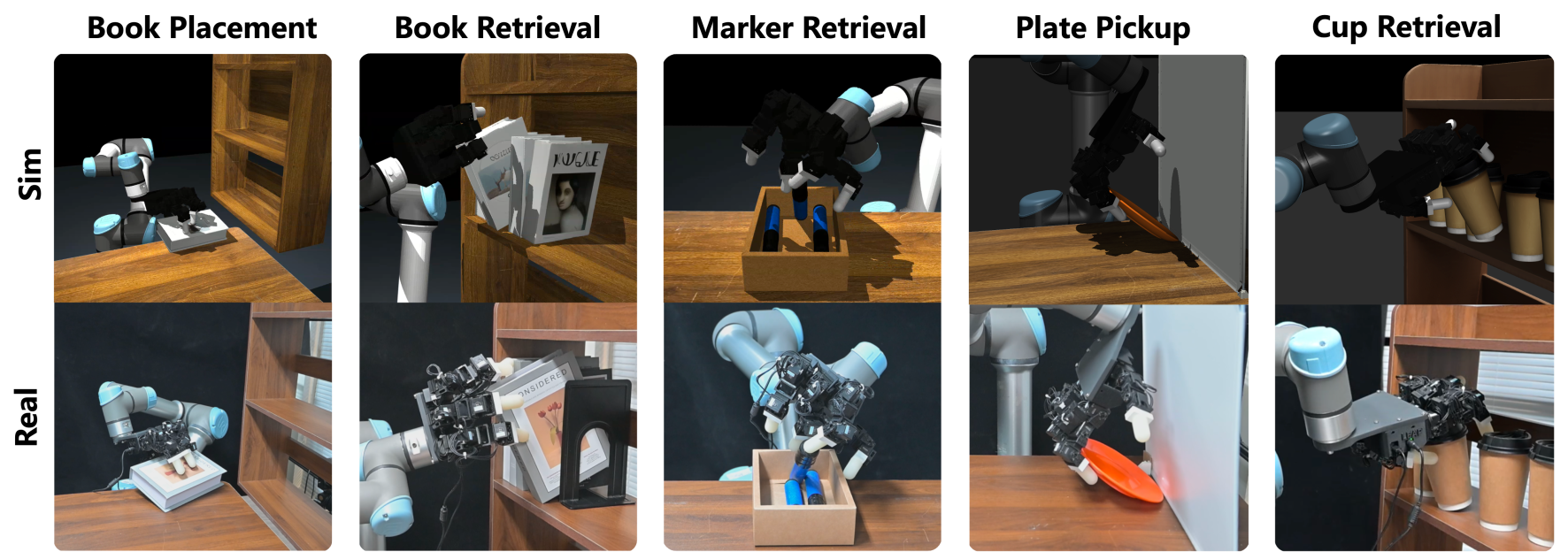}
    \caption{
        Corresponding contact-rich manipulation stages
        in simulation and on real hardware across five
        tasks on UR5e--LEAP.
    }

    \label{fig:exp_sim2real}
\end{figure*}

Fig.~\ref{fig:exp_sim2real} illustrates corresponding
simulation and real-world manipulation stages.

\begin{figure*}[t]
    \centering
    \includegraphics[width=0.97\textwidth]{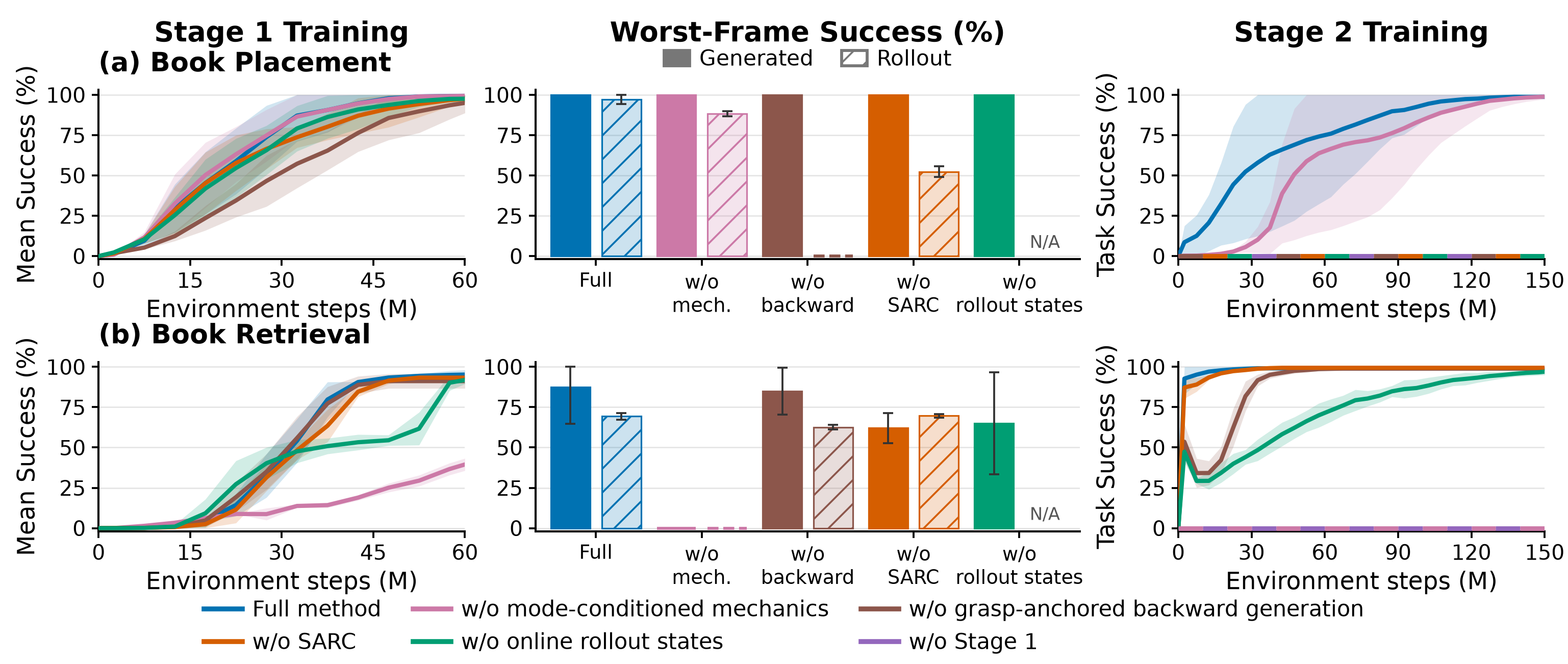}
    \caption{
        Ablation studies on (a) Book Placement
        and (b) Book Retrieval.
        Left: Mean local transition success
        during Stage-1 training.
        Middle: Worst-frame transition success
        evaluated from generated and online
        rollout reset states.
        Right: Whole-task success during
        Stage-2 training, evaluated from
        the task start.
        Solid lines and bars indicate means
        across independent training seeds,
        while shaded regions and error bars
        represent $\pm 1$ standard deviation.
        N/A indicates unavailable rollout
        reset states.
    }
    \label{fig:ablation}
\end{figure*}

\textbf{Sim-to-Real Transfer.}
Visuomotor success decreases from 87.4--97.6\% in simulation
(Table~\ref{tab:exp_sim_distillation}) to 35--70\% on hardware.
Despite this gap, EnvDex enables physical execution across
all five tasks without task-specific real-robot demonstrations.

\subsection{Ablation Studies}
\label{sec:exp_ablation}

We ablate five components on Book Placement and
Book Retrieval using UR5e--LEAP
(Fig.~\ref{fig:ablation}).

\subsubsection{Generator Components}
To address \textbf{Q3}, we ablate mode-conditioned
mechanics and grasp-anchored backward generation.
Removing mode-conditioned mechanics has a
task-dependent impact. 
For Book Retrieval,
Stage-1 learning is severely impaired, with
zero worst-frame success, and Stage 2 fails
to learn the task. For Book Placement,
it mainly slows Stage-2 convergence.
These results highlight the importance of
mode-specific mechanical screening in providing
effective contact initializations.

Removing grasp-anchored backward generation
reduces the worst-frame rollout success on
Book Placement from 97.1\% to 0\%,
while Stage-1 average success remains high.
The resulting policy fails to learn the whole
task, whereas its effect on Book Retrieval
is considerably smaller.
This suggests that backward generation
facilitates reliable handoffs between
nonprehensile and prehensile stages by
guiding upstream contact configurations
toward subsequent grasps.

\subsubsection{Curriculum Components}
To address \textbf{Q4}, we ablate SARC,
online rollout states, and Stage-1 pretraining.
Without SARC, Book Placement achieves high
average local success, but its worst-frame
rollout success drops from 97.1\% to 52.3\%,
and Stage 2 fails to learn the task.
Book Retrieval is less affected, suggesting that SARC
is particularly beneficial when a subset of local
transitions remains difficult despite high average success.

Removing online rollout states prevents whole-task
learning on Book Placement and substantially slows
convergence on Book Retrieval, highlighting the value
of policy-visited states beyond generator resets.
Without Stage-1 pretraining, neither task is learned
within the evaluated budget, underscoring the importance
of local transition learning before whole-task optimization.

These results highlight the complementary roles of
mechanics-guided contact generation and curriculum
learning in facilitating inter-stage handoffs, improving
learning efficiency, and enabling continuous multi-stage
manipulation.

\section{Discussion and Limitations}

A key insight is that contact generation need not solve
the entire manipulation problem. Mechanically plausible
and temporally compatible reset states guide policy
learning, while RL learns finger and wrist coordination.
This combination is particularly useful when locally
plausible contact interactions must also accommodate
subsequent manipulation stages.

\textbf{Limitations.}
EnvDex currently models sliding, pivoting, and grasping.
Richer contact models could broaden its applicability.
Real-world execution remains sensitive to reconstruction
and perception errors and dynamics discrepancies.
We rely on domain randomization rather than comprehensive
system identification, leaving room for better sim-to-real transfer.

\section{Conclusion}

We presented EnvDex, a framework for learning dexterous
manipulation with environmental contacts from a single
object-pose trajectory and reconstructed scene geometry
per task.
EnvDex combines mechanics-guided contact generation,
two-stage RL, and visuomotor distillation to learn continuous
multi-stage manipulation without task-specific robot
demonstrations, as validated across five tasks in simulation
and on real hardware.
Our work highlights the potential of combining contact
reasoning and policy learning to enable autonomous
dexterous manipulation with minimal human guidance.

\bibliographystyle{IEEEtran}
\bibliography{references}

\end{document}